\documentclass[11pt]{article}
\usepackage[margin=1in]{geometry}
\usepackage{amsmath,amssymb}
\usepackage{booktabs}
\usepackage{graphicx}
\usepackage{xcolor}
\usepackage[numbers,sort&compress]{natbib}
\usepackage[colorlinks=true,linkcolor=blue!60!black,citecolor=blue!60!black,urlcolor=blue!60!black]{hyperref}
\newcommand{\cref}[1]{\autoref{#1}}
\newcommand{\Cref}[1]{\autoref{#1}}

\newcommand{\J}{\mathcal{J}}
\newsavebox{\paperTabular}
\newenvironment{boundedtabular}[1]
  {\begin{lrbox}{\paperTabular}\begin{tabular}{#1}}
  {\end{tabular}\end{lrbox}%
   \ifdim\wd\paperTabular>\linewidth
     \resizebox{\linewidth}{!}{\usebox{\paperTabular}}%
   \else
     \usebox{\paperTabular}%
   \fi}
\newcommand{\paperfigure}[1]{%
  \includegraphics[width=\linewidth,height=.72\textheight,keepaspectratio,clip]{#1}}

\title{A Shared Vocabulary for Latent Thoughts:\\
Training-Free Cross-Model Transfer of Intermediate Representations\\
via Jacobian-Lens Directions}
\author{
Julian Serdyuk$^{1}$ \qquad Roman Ischenko$^{1}$\\[0.35em]
\\
$^{1}$ Lomonosov Moscow State University, Moscow, Russia
}

\date{}
\hypersetup{
  pdftitle={A Shared Vocabulary for Latent Thoughts},
  pdfauthor={Julian Serdyuk, Roman Ischenko}
}

\begin{document}
\maketitle

\begin{abstract}
Can one language model supply an intermediate entity that another model uses to answer a different question?
We express a source activation in a fixed dictionary of country names using Jacobian-lens (J-lens)
directions. We replace the corresponding coefficients at the last prompt position in a second model,
without fitting a cross-model map. On synthetic two-hop questions that both models initially answer
correctly, the recipient switches to the source country's attribute in 23--48\% of cases across 16
directed model pairs from four families. Random bases yield at most 1.35\%. When the two questions
ask for different attributes, transfer succeeds in 21--35\% of cases across six pairs.
Permuting the word correspondence redirects answers toward the country assigned the source's
coefficient. With layer and scale selected separately for each method on development countries,
J-lens transfer exceeds logit-lens transfer in 15 of 16 pairs on a held-out split, with one tie.
On Compositional Celebrities, always transferring J-coordinates from a larger model improves
the recipient's next-token score by 3.2--6.2 percentage points across five pairs. Logit-lens
coordinates give similar gains, and a text hint usually helps more. The clearest evidence
concerns named countries in two-hop questions. We find no advantage for arithmetic intermediates
or for J-space as a distillation target over standard distillation.
\end{abstract}

\section{Introduction}
Recent interpretability work found that language models maintain a small set of verbalizable
representations that behave like a global workspace~\citep{gurnee2026workspace}. The Jacobian lens
(J-lens) reads this workspace by averaging the input--output Jacobian of the residual stream over a text
corpus, yielding for every token a direction whose activation predicts that the model will say the token
later. On a prompt such as \emph{``The number of legs on the animal that spins webs is''}, the concept
\emph{spider} appears in J-space at middle layers, and swapping it for \emph{ant} changes the answer from 8
to 6.

Each token indexes a direction in its model's residual stream. \citet{wang2026jcomm} use this
correspondence to communicate intermediate readouts between models. We ask which intermediate
variable a recipient can use when the two models face different questions. Suppose the source
is asked for the currency of the country where the Colosseum stands. Can its hidden state lead
the recipient to name Rome when asked for the capital of a different country? We test this by
replacing only the coefficients associated with a fixed set of country names. Reassigning those
coefficients to other countries predicts specific changes in the recipient's answers.

\begin{figure}[t]
\centering
\paperfigure{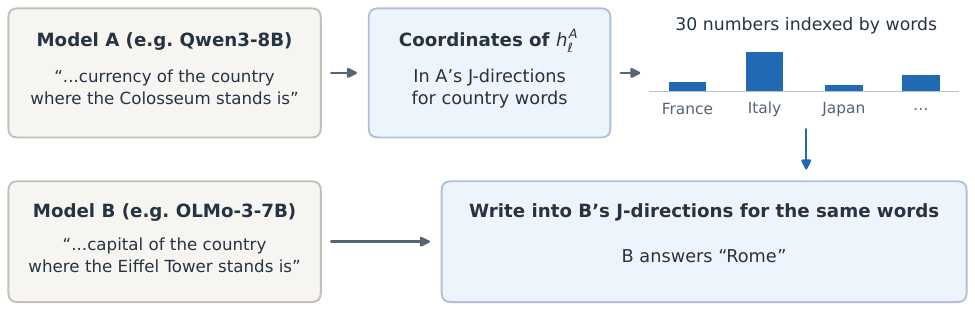}
\caption{Training-free cross-model latent transfer. Model $A$ computes the bridge entity (Italy) latently.
We express its mid-layer state as coordinates over $A$'s own J-lens directions of country words and write
these coordinates into the span of $B$'s own J-directions of the same words. $B$, asked about a different
country, then answers about Italy. The shared dictionary supplies the correspondence.}
\label{fig:schematic}
\end{figure}

We study two-hop questions in which the intermediate entity (the bridge) must
be inferred from a description. We report four findings.
\begin{enumerate}
\item \textbf{Cross-model latent transfer without a learned map} (\cref{sec:cross}). Writing a source model's
J-coordinates into a different model switches its answer to the source's bridge in all 16 tested pairs spanning four
model families. J exceeds the logit lens at matched layers in all 16 pairs. With independent layer
and scale selection on development countries, it leads in 15 pairs and ties in one on the first
test split. We also vary pair sampling and the lens budget (30 prompts suffice in some settings). Learned stitching maps outperform
our method in three of four comparisons when allowed to replace the full state.
\item \textbf{What is transferred} (\cref{sec:what}). When the source and recipient are asked
about different attributes, the recipient often supplies the attribute it was asked for about
the source country. Reassigning word coordinates redirects answers toward the reassigned country.
Results for people are sensitive to whether the basis includes the answer (\cref{sec:beyond}).
\item \textbf{Knowledge offloading} (\cref{sec:offload}). A larger model's coordinates
raise a smaller model's next-token score on Compositional Celebrities by 3.2--6.2 percentage
points across five pairs at the default scale. A text hint usually gives a larger gain
in the directly compared settings.
\item \textbf{J-directions as an intervention map} (\cref{sec:within}). In eight models,
country J-directions give higher interchange rates than logit-lens directions. They also
outperform the tuned lens in the seven models where it is available and J++ on Qwen3-4B.
\end{enumerate}
We also report what does not work: arithmetic intermediates, months, categorical attributes of chemical elements
and animals, and the use of J-space as an intermediate target for knowledge distillation (\autoref{app:distill}).

\section{Background}
\paragraph{Lenses.} For a residual state $h_\ell$ at layer $\ell$, the logit lens~\citep{nostalgebraist2020logitlens}
reads $\mathrm{softmax}(W_U\,\mathrm{norm}(h_\ell))$. The tuned lens~\citep{belrose2023tuned} learns an affine
translator per layer. The Jacobian lens~\citep{gurnee2026workspace} uses
$\J_\ell = \mathbb{E}_{x,t}[\sum_{t'\ge t}\partial h_{\mathrm{final},t'}/\partial h_{\ell,t}]$,
summing over current and later output positions and averaging over source positions and texts.
It reads $\mathrm{softmax}(W_U\,\mathrm{norm}(\J_\ell h_\ell))$. Linearizing the readout, the direction associated
with token $c$ at layer $\ell$ is $u_{\ell,c} = \J_\ell^\top (g \odot w_c)$, where $w_c$ is the unembedding row
and $g$ the final-norm gain (for the logit lens, $\J_\ell=I$; for the tuned lens, $\J_\ell = I + A_\ell$).
J++~\citep{ayonrinde2026jpp} filters Jacobian components to improve readout at early layers.

\paragraph{Vocabulary-indexed transfer.} Our operator (\autoref{sec:cross}) uses the lens directions of a fixed set of
$k$ entity words as a non-orthogonal basis $U\in\mathbb{R}^{d\times k}$ in each model. A state is summarized by its
coordinates $c=U^{+}h$, one per word, and a destination state is edited by setting its coordinates to the
(rescaled) source coordinates while leaving the orthogonal complement of $\mathrm{span}(U)$ untouched. Within one
model this \emph{coordinate replacement} is equivalent to an interchange intervention on $\mathrm{span}(U)$;
across models the bases differ, and the only correspondence between them is that column $i$ belongs to the same
word in both. The interface therefore assumes a shared, pre-specified vocabulary of candidate entities, but no
learned map, no paired examples for fitting a map and no gradient updates.

\paragraph{Interchange interventions.} Given a base input $b$ and a source input $s$ that differ in a
latent variable, an interchange intervention replaces the component of $h^{(b)}_\ell$ in a subspace with the
corresponding component of $h^{(s)}_\ell$: $h \leftarrow h + Q Q^\top (h^{(s)} - h)$, $Q$ an orthonormal
basis~\citep{geiger2024das}. Success means the model's output follows the source's value of the variable.

\section{Setup}
\paragraph{Models and lenses.} Qwen3-1.7B/4B/8B/14B/32B~\citep{qwen3},
\href{https://huggingface.co/allenai/Olmo-3-1025-7B}{OLMo-3-7B}~\citep{olmo3},
Phi-3.5-mini~\citep{phi3} and SmolLM3-3B~\citep{smollm3}. J-lenses for Qwen3 and OLMo-3 are the public
Neuronpedia WikiText lenses; for Phi-3.5 (300 prompts, with a 1,000-prompt sensitivity check) and SmolLM3
(300 prompts) we fit our own with the reference implementation. Tuned lenses are trained by us on WikiText-103. J++ is available for Qwen3-4B.
Tuned lenses were added later for Qwen3-4B, Qwen3-14B and SmolLM3-3B (same recipe); training one for Qwen3-32B did
not fit into the memory of a single 80\,GB GPU.

\paragraph{Data.} (i) A synthetic two-hop set: 30 countries $\times$ 3 descriptive bridges $\times$ 4
attributes (capital, language, currency, continent), 357 prompts such as \emph{``The capital of the country
where the Colosseum stands is''}; three questions about the capital of Mexico are omitted
because its reference field is empty. All 30 countries have a single-token form in Qwen3, OLMo-3
and SmolLM3. For Phi-3.5, four names require a fallback (\autoref{app:impl}).
(ii) \href{https://github.com/ofirpress/self-ask}{Compositional Celebrities}~\citep{press2023compositionality},
whose bridge is a celebrity's birth country, in three subsets:
for interventions and transfer up to 150 questions from each of the 14 birthplace categories with a single-token
birth country (2100 questions; 95 countries for Qwen/OLMo/SmolLM3, 41 for Phi); for knowledge offloading all
questions of the seven categories used for next-token scoring (2611 questions, 95 countries); for multi-token
entities all 118 birth countries.
(iii) \href{https://huggingface.co/datasets/soheeyang/TwoHopFact}{TwoHopFact}~\citep{yang2024latent} subsets with single-token city and
organization bridges; (iv) people, chemical elements and animals (\autoref{sec:beyond}).

\paragraph{Evaluation protocol.} We distinguish three quantities.
\emph{Conditional transfer success} is measured on correctly answered destination prompts paired
with correctly answered source prompts. On the main synthetic test, for each eligible destination
we sample one source with a different country and a different, defined reference answer for the
destination attribute. Success means the edited model matches that reference.
\emph{Unconditional accuracy} (\autoref{sec:offload}) uses every question in the specified subset.
\emph{Knowledge-gap recovery} measures corrections on a subset defined by separate one-hop tests.
For these scores, we decode the greedy next token, strip whitespace and lowercase both prediction
and reference. A nonempty prediction counts if it equals the reference or is a prefix of at least
two characters. We call this the \emph{next-token score}. It can credit incomplete or ambiguous
answers. We also check six-token continuations for four pairs (\autoref{sec:cross}).
Item sets and sampled pairs can vary across analyses.
For the main comparison we selected layers by sweeps on the evaluation items; \autoref{sec:cross} reports sweeps and a separate held-out evaluation.

\paragraph{Subspaces.} For each model and layer we stack the lens directions of all bridge entities in
the dataset (30 or 95 countries), $U_\ell\in\mathbb{R}^{d\times k}$. Controls: random Gaussian bases of the same
rank; J-directions of 30 unrelated words; J-directions of the answers (capitals).

\section{J-directions as a training-free intervention map}\label{sec:within}
We test three properties at the last prompt position, sweeping layers: \textbf{same}: interchange between
two prompts about the same attribute of different countries (success = answer switches to the source
country's attribute); \textbf{cross}: the source asks a \emph{different} attribute (e.g.\ currency of
Italy), the base asks the capital of France; success = base answers \emph{Rome}. Full-residual patching
fails this test (it carries the source's answer), so it isolates the latent variable; \textbf{ablate}:
projecting the subspace out of the clean run (necessity).

\begin{table}[t]
\centering\small
\caption{Within-model interventions on synthetic two-hop questions. Same and cross give
switch rates for matching and different attributes. Ablate gives the fraction of initially
correct items still correct after projection. Layers are zero-based indices over model depth.
$^\dagger$For Qwen3-32B, ablation uses layer 58 (at 56, J .87, logit .96, random 1.00).}
\label{tab:within}
\begin{boundedtabular}{llccc}
\toprule
model & layer & same J / logit / tuned & cross J / logit / tuned / full & ablate J / logit / tuned / rand\\
\midrule
Qwen3-1.7B & 22/28 & \textbf{.39} / .24 / .13 & \textbf{.34} / .22 / .13 / .04 & \textbf{.71} / .81 / .84 / .96\\
Qwen3-4B & 30/36 & \textbf{.39} / .15 / .09 & \textbf{.30} / .12 / .07 / .03 & \textbf{.74} / .85 / .87 / 1.00\\
Qwen3-8B & 30/36 & \textbf{.29} / .14 / .07 & \textbf{.28} / .09 / .03 / .02 & \textbf{.80} / .90 / .93 / 1.00\\
Qwen3-14B & 34/40 & \textbf{.24} / .12 / .06 & \textbf{.17} / .09 / .06 / .02 & \textbf{.78} / .90 / .90 / .99\\
Qwen3-32B & 56$^\dagger$/64 & \textbf{.22} / .05 / -- & \textbf{.16} / .05 / -- / .02 & \textbf{.75} / .90 / -- / .99\\
OLMo-3-7B & 26/32 & \textbf{.25} / .17 / .13 & \textbf{.17} / .10 / .07 / .02 & \textbf{.71} / .82 / .83 / .98\\
Phi-3.5-mini & 24/32 & \textbf{.36} / .26 / .10 & \textbf{.30} / .25 / .10 / .01 & \textbf{.58} / .62 / .78 / .99\\
SmolLM3-3B & 28/36 & \textbf{.39} / .02 / .03 & \textbf{.29} / .02 / .03 / .04 & \textbf{.72} / .98 / .95 / .98\\
\bottomrule
\end{boundedtabular}
\end{table}

\paragraph{Results.} \Cref{tab:within} summarizes the main pattern: in the layers where the bridge first
reaches the last position (about 65--85\% depth), the span of country J-directions carries the latent
variable much better than logit-lens or tuned-lens directions, transfers it across attributes (where
full patching fails), and gives the largest ablation drop among the country-word bases. Paired bootstrap over pairs (10k resamples)
gives J $-$ logit differences of $+0.08$ to $+0.24$ with all 95\% CIs excluding zero for the
seven models of the first study, and $+0.37$ [$+0.31$, $+0.44$] for SmolLM3-3B, whose logit-lens directions are
almost useless as an intervention basis (.02). The same ordering holds on Compositional Celebrities for the
first seven models (e.g.\ Qwen3-8B,
same at layer 30, .34/.19/.11 for J/logit/tuned, and cross at layer 28, .17/.09/.10 with full patching at .03).

\begin{figure}[t]
\centering
\paperfigure{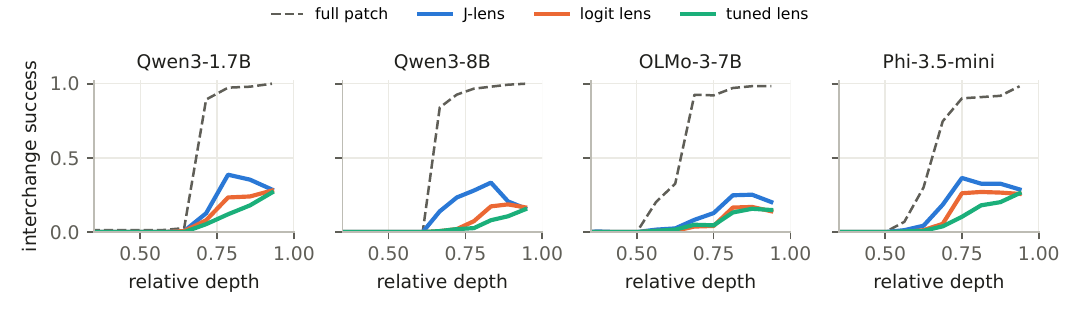}
\caption{Interchange success (same-attribute) by relative depth for two Qwen3 models, OLMo-3-7B and Phi-3.5-mini. \autoref{tab:within} gives additional model results.
Full-residual patching saturates once the bridge reaches the last position; within that region the
30-dimensional span of country J-directions carries the latent variable better than the spans of
logit-lens and tuned-lens directions of the same words.}
\label{fig:within}
\end{figure}

\paragraph{Controls.} J-directions of 30 unrelated words give near-zero cross-attribute transfer (at most .01) and
ablation results close to the random controls, arguing against an explanation in terms of arbitrary directions~\citep{ostrow2026theory}. J-directions of the answer tokens (capitals) give partial transfer (\autoref{tab:controls}).

\paragraph{Reading and intervening.} On a separate set of 93 multi-hop probes for
Qwen3-8B, we counted whether the bridge appeared among the ten highest-scoring tokens at
the last position in any layer from 8 through 25. This occurred for 19 probes with the tuned
lens and six with J. The order reverses for interchange on our country data
(\autoref{tab:within}). The tasks and items differ. J++ improves readout
over the J-lens~\citep{ayonrinde2026jpp} but is weaker for interchange on Qwen3-4B in a separate
150-pair comparison (.34 vs .41 at layer 30).

\paragraph{Cost.} On one H100, 30-prompt WikiText fits took 3 min for Qwen3-1.7B and 17 min for Qwen3-8B.
Interchange rates were .36/.39 (1.7B) and .29/.29 (8B) for the 30-prompt/public lenses.

\section{Cross-model latent transfer}\label{sec:cross}
\paragraph{Operator.} Source model $A$ reads a prompt whose bridge is $X$; destination $B$ reads a prompt
about the same attribute of $Y$. Let $U^A\in\mathbb{R}^{d_A\times k}$ and $U^B\in\mathbb{R}^{d_B\times k}$ stack
the J-directions of the same $k$ entity words, in the same order, at layers $\ell_A$ and $\ell_B$ (the columns
are not orthogonal; $U^{+}=(U^\top U)^{-1}U^\top\in\mathbb{R}^{k\times d}$ is the Moore--Penrose pseudo-inverse,
well defined since both stacks have full column rank $k$). We compute $A$'s coordinates
$c_A = U^{A+} h^A_{\ell_A}\in\mathbb{R}^k$ (one number per word) at the last position and overwrite $B$'s
coordinates there:
\[h^B_{\ell_B} \leftarrow h^B_{\ell_B} + U^B\big(\kappa\, c_A - U^{B+} h^B_{\ell_B}\big),\qquad
\kappa = \frac{\operatorname{median}\,\lvert U^{B+} h^B\rvert}{\operatorname{median}\,\lvert U^{A+} h^A\rvert},\]
where each median runs over all coordinates of the first 40 source or destination states
in the sampled evaluation pairs. The ratio uses marginal magnitudes only. Pairing and labels
enter sample selection, while the formula itself requires no alignment or labels. The update changes $h^B$ only inside
$\mathrm{span}(U^B)$ and sets its coordinates to $\kappa c_A$ in exact arithmetic. The only cross-model alignment is through
the country \emph{word}; tokenizers, widths and training data differ across families. With $A=B$ and $\kappa=1$, this
reduces to an interchange within the shared subspace and reproduces \cref{sec:within}.

\begin{table}[t]
\centering\small
\caption{Cross-model transfer on synthetic questions with matching attributes.
Both prompts are initially answered correctly. Success means the recipient gives the
answer for the source country. Intervals use a paired bootstrap over prompt pairs.}
\label{tab:cross}
\begin{boundedtabular}{lrcccc}
\toprule
source $\to$ destination & $n$ & J & logit & rand & J $-$ logit [95\% CI]\\
\midrule
Qwen3-8B $\to$ Qwen3-1.7B & 223 & \textbf{.41} & .31 & .01 & $+.10$ [$+.05$, $+.14$]\\
Qwen3-32B $\to$ Qwen3-1.7B & 223 & \textbf{.48} & .32 & .00 & $+.16$ [$+.11$, $+.21$]\\
Qwen3-8B $\to$ Qwen3-4B & 239 & \textbf{.48} & .08 & .00 & $+.39$ [$+.33$, $+.46$]\\
Qwen3-1.7B $\to$ Qwen3-8B & 255 & \textbf{.28} & .15 & .00 & $+.13$ [$+.09$, $+.17$]\\
Qwen3-8B $\to$ OLMo-3-7B & 242 & \textbf{.26} & .19 & .00 & $+.07$ [$+.04$, $+.11$]\\
Qwen3-8B $\to$ Phi-3.5-mini & 233 & \textbf{.28} & .13 & .00 & $+.15$ [$+.11$, $+.21$]\\
OLMo-3-7B $\to$ Qwen3-1.7B & 223 & \textbf{.39} & .30 & .00 & $+.09$ [$+.05$, $+.14$]\\
Phi-3.5-mini $\to$ Qwen3-1.7B & 223 & \textbf{.40} & .31 & .01 & $+.09$ [$+.03$, $+.15$]\\
Qwen3-8B $\to$ SmolLM3-3B & 208 & \textbf{.40} & .03 & .00 & $+.37$ [$+.31$, $+.44$]\\
SmolLM3-3B $\to$ Qwen3-1.7B & 223 & \textbf{.41} & .09 & .00 & $+.32$ [$+.26$, $+.38$]\\
OLMo-3-7B $\to$ SmolLM3-3B & 208 & \textbf{.31} & .02 & .00 & $+.29$ [$+.23$, $+.35$]\\
SmolLM3-3B $\to$ OLMo-3-7B & 242 & \textbf{.27} & .10 & .00 & $+.17$ [$+.12$, $+.22$]\\
Phi-3.5-mini $\to$ SmolLM3-3B & 208 & \textbf{.33} & .07 & .00 & $+.26$ [$+.20$, $+.32$]\\
SmolLM3-3B $\to$ Phi-3.5-mini & 233 & \textbf{.33} & .04 & .00 & $+.29$ [$+.23$, $+.35$]\\
OLMo-3-7B $\to$ Phi-3.5-mini & 233 & \textbf{.28} & .21 & .00 & $+.07$ [$+.03$, $+.12$]\\
Phi-3.5-mini $\to$ OLMo-3-7B & 242 & \textbf{.23} & .18 & .00 & $+.05$ [$+.01$, $+.10$]\\
\midrule
\multicolumn{6}{l}{\emph{self-controls:} Qwen3-1.7B $\to$ itself .38 / .23 / .01; Qwen3-8B $\to$ itself .31 / .17 / .00}\\
\bottomrule
\end{boundedtabular}
\end{table}

\paragraph{Results.} \Cref{tab:cross}: transfer works in all 16 tested pairs and sometimes
reaches or exceeds within-model interchange (e.g.\ 8B$\to$1.7B .41 vs 1.7B self .38). On Compositional
Celebrities (95 shared countries, or 41 with Phi-3.5) the pattern replicates (J/logit/rand; J $-$ logit with paired bootstrap 95\% CI):
Qwen3-8B$\to$Qwen3-1.7B .38/.30/.02 ($+.08$ [$+.03$, $+.15$]), Qwen3-8B$\to$OLMo-3-7B .28/.21/.00 ($+.07$
[$+.04$, $+.11$]), Qwen3-8B$\to$Phi-3.5 .42/.31/.00 ($+.11$ [$+.06$, $+.16$]), OLMo-3-7B$\to$Qwen3-1.7B .30/.15/.00
($+.15$ [$+.07$, $+.22$]), Qwen3-32B$\to$Qwen3-1.7B .39/.29/.00 ($+.10$ [$+.03$, $+.16$]; source layer 60; the source
layer matters: 48/52/56 give .10/.19/.30), Qwen3-8B$\to$SmolLM3-3B .44/.06/.02 ($+.39$ [$+.32$, $+.46$]) and
SmolLM3-3B$\to$Qwen3-1.7B .23/.07/.02 ($+.16$ [$+.10$, $+.23$]).
The respective pair counts are 122, 224, 221, 122, 122, 196 and 122.

With city bridges (TwoHopFact), Qwen3-8B$\to$Qwen3-1.7B gives .21 for J vs .00 for logit; cross-family
pairs had too few shared single-token cities to evaluate, and organization bridges had too few correctly
answered prompts in any model to draw conclusions.

\begin{figure}[t]
\centering
\paperfigure{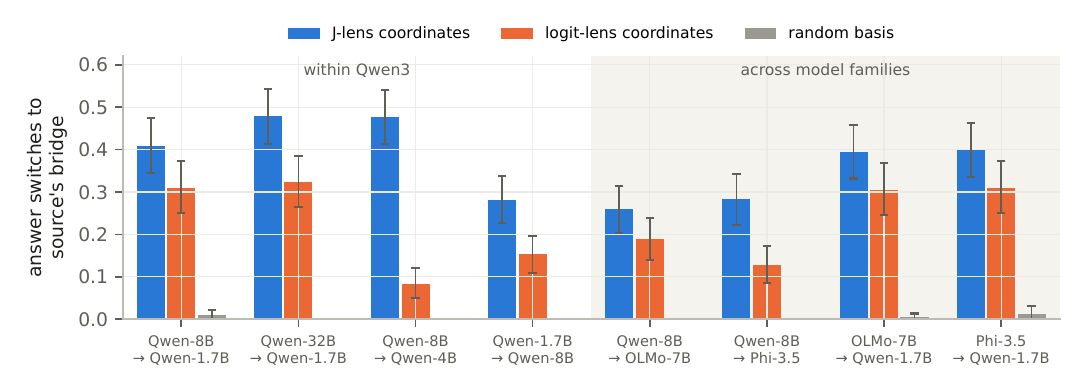}
\caption{Cross-model transfer on the synthetic two-hop set (\cref{tab:cross}). Bars for eight representative pairs: fraction of
destination prompts whose answer switches to the attribute of the source country; error bars: 95\% bootstrap CI.
Shaded: pairs across model families with different tokenizers and widths.}
\label{fig:cross}
\end{figure}

\begin{figure}[t]
\centering
\paperfigure{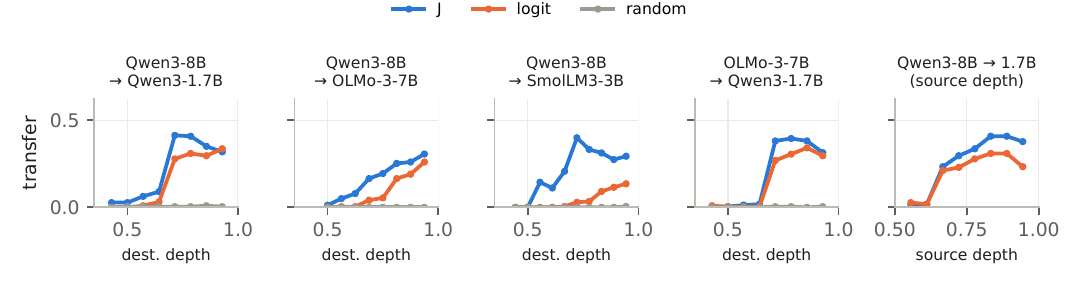}
\caption{Cross-model transfer as a function of the destination layer (first four panels, source layer fixed) and of
the source layer (last panel, destination layer 22), for J-lens, logit-lens and random bases. Depth is relative to
the number of layers of the swept model.}
\label{fig:layers}
\end{figure}

\paragraph{Robustness to layer choice.} \autoref{fig:layers} sweeps the destination layer for four pairs and the
source layer for one. Wherever transfer is non-zero, J is at or above the logit lens over a range of layers rather
than at a single selected one; the two converge only at the last layers, where the Jacobian approaches the
identity. For Qwen3-8B$\to$OLMo-3-7B transfer keeps rising up to the last tested layer (layer 30: J .30, logit .26),
so the layer used in \autoref{tab:cross} is not the most favourable one. In four pairs, choosing the destination layer on half of the
destination countries and evaluating on the other half gives similar J results (Qwen3-8B$\to$Qwen3-1.7B .40,
$\to$OLMo-3-7B .26, $\to$SmolLM3-3B .40, OLMo-3-7B$\to$Qwen3-1.7B .38), with changes of at most .02 relative to the main table for these pairs. The layers
in \autoref{tab:cross} were, however, chosen for J and the logit lens was evaluated at the same layer; at its own
cross-fitted layer the logit lens rises (.34, .26, .11, .34), which removes the J advantage for Qwen3-8B$\to$OLMo-3-7B
and narrows it for the other pairs, with the largest gap for SmolLM3-3B.
\paragraph{Separate selection of layer and scale.} We also used a stricter protocol with a
development and a test half split by destination country. We fixed the source layer at the
even index nearest 80\% of depth. For each basis separately, we selected a destination layer
(60--85\% depth in five-point steps, rounded to even indices) and a multiplier of $\kappa$
on the development half. Only development states entered the scale estimate. All 30 names
remained in both dictionaries, and source countries could recur across halves.
With multipliers $\{1,1.5,2,3,4,6\}$, the mean test rates across the 16 pairs were 58.4\% for J
and 41.4\% for logit (split seed 1). J led in 15 pairs, tying for Qwen3-32B$\to$Qwen3-1.7B.
Twelve of the 16 individual 95\% intervals for the difference excluded zero
(10,000 paired bootstrap draws clustered by source country). With two further splits
(seeds 2 and 3), J led in all 32 comparisons. The splits reuse examples and models.
These are sensitivity checks on the same benchmark.

\paragraph{Scoring sensitivity.} We also checked whether the reference string occurred with
alphabetic word boundaries in the first six greedily generated tokens. For Qwen3-8B as source,
J transfer changed from .408 to .439 into Qwen3-1.7B, .260 to .298 into OLMo-3-7B and
.399 to .428 into SmolLM3-3B. For OLMo-3-7B$\to$Qwen3-1.7B it changed from .395 to .430.
J remained above logit in all four comparisons. This check does not cover the celebrity data.

\paragraph{Robustness to pair sampling.} Repeating all sixteen pairs with two further random draws of
destination--source pairs (seeds 1, 2), J exceeds logit in every pair under every seed (smallest per-seed difference
$+.04$); the seed standard deviation of J transfer is below .045 (population standard deviation). Seed 0, reported in \autoref{tab:cross}, is on the
high side for some pairs (e.g.\ Qwen3-32B$\to$Qwen3-1.7B: .48, .37, .43; mean .43); means over the three seeds range
from .24 to .44 for J and from .02 to .31 for logit.

\paragraph{Robustness of the operator.} In all sixteen pairs, unit-normalizing the columns of both bases or using a
symmetric (L\"owdin) orthogonalization that preserves the word index gives the same transfer as the plain
pseudo-inverse (within $\pm.03$); mild ridge regularization is harmless ($\lambda{=}10^{-3}$) while strong
regularization can destroy the signal ($10^{-1}$ gives .00 for Qwen3-8B$\to$OLMo-3-7B).
Halving $\kappa$ reduces transfer to .07--.18. Doubling it increases transfer in 13 of 16 pairs
to .40--.71, though for Qwen3-32B$\to$Qwen3-1.7B the gain is just one example (.480 to .484).
All three decreases occur with OLMo-3-7B as recipient. At $4\times$, rates range from .05 to .51.
To compare the two bases at their own best scale without tuning on
the evaluation items, we choose the multiplier of $\kappa$ (from $\{0.5,1,1.5,2,3,4,6\}$) on one half of the
destination items and evaluate on the other half, and vice versa, with halves split by destination country
(\autoref{tab:kappa}). With one calibrated scalar per model pair, J transfer is .17--.68 and improves in 14 of 16 pairs.
Logit-lens transfer is .13--.49. The point estimates for the J advantage are .03--.40. The smallest is for
Phi-3.5$\to$OLMo-3-7B ($+.03$ [$.00$, $+.07$]), where neither basis gains from rescaling.
Selected multipliers vary across pairs and folds (J $1$--$3\times$, logit $0.5$--$6\times$).
Part of the large J advantage for Qwen3-8B$\to$Qwen3-4B at the label-free scale (.48 vs .08) is a scaling effect for the
logit basis; at calibrated scales it is .68 vs .49. A label-free estimator that matches the typical largest
coordinate instead of the median coordinate is worse in all pairs.

\begin{table}[t]
\centering\small
\caption{Transfer at the label-free scale $\kappa$ (median) and with the multiplier of $\kappa$ calibrated by
2-fold cross-fitting over destination countries (``cal.''). Last column: J $-$ logit at calibrated scales,
paired bootstrap 95\% CI.}
\label{tab:kappa}
\begin{boundedtabular}{lcccc|c}
\toprule
 & \multicolumn{2}{c}{J} & \multicolumn{2}{c|}{logit} & \\
source $\to$ destination & median & cal. & median & cal. & J $-$ logit (cal.)\\
\midrule
Qwen3-8B $\to$ Qwen3-1.7B & .41 & \textbf{.52} & .31 & .40 & $+.12$ [$+.08$, $+.17$]\\
Qwen3-32B $\to$ Qwen3-1.7B & .48 & \textbf{.51} & .32 & .45 & $+.05$ [$+.00$, $+.10$]\\
Qwen3-8B $\to$ Qwen3-4B & .48 & \textbf{.68} & .08 & .49 & $+.20$ [$+.14$, $+.26$]\\
Qwen3-1.7B $\to$ Qwen3-8B & .28 & \textbf{.43} & .15 & .36 & $+.08$ [$+.04$, $+.11$]\\
Qwen3-8B $\to$ OLMo-3-7B & .26 & \textbf{.30} & .19 & .23 & $+.07$ [$+.03$, $+.10$]\\
Qwen3-8B $\to$ Phi-3.5 & .28 & \textbf{.61} & .13 & .48 & $+.12$ [$+.08$, $+.17$]\\
OLMo-3-7B $\to$ Qwen3-1.7B & .39 & \textbf{.56} & .30 & .47 & $+.09$ [$+.05$, $+.15$]\\
Phi-3.5 $\to$ Qwen3-1.7B & .40 & \textbf{.46} & .31 & .34 & $+.13$ [$+.07$, $+.18$]\\
Qwen3-8B $\to$ SmolLM3-3B & .40 & \textbf{.65} & .03 & .25 & $+.40$ [$+.34$, $+.46$]\\
OLMo-3-7B $\to$ SmolLM3-3B & .31 & \textbf{.50} & .02 & .30 & $+.21$ [$+.15$, $+.26$]\\
SmolLM3-3B $\to$ Qwen3-1.7B & .41 & \textbf{.52} & .09 & .39 & $+.12$ [$+.06$, $+.18$]\\
SmolLM3-3B $\to$ OLMo-3-7B & .27 & \textbf{.27} & .10 & .20 & $+.07$ [$+.02$, $+.12$]\\
Phi-3.5 $\to$ SmolLM3-3B & .33 & \textbf{.49} & .07 & .26 & $+.23$ [$+.17$, $+.29$]\\
SmolLM3-3B $\to$ Phi-3.5 & .33 & \textbf{.52} & .04 & .38 & $+.15$ [$+.08$, $+.21$]\\
OLMo-3-7B $\to$ Phi-3.5 & .28 & \textbf{.40} & .21 & .34 & $+.06$ [$+.01$, $+.11$]\\
Phi-3.5 $\to$ OLMo-3-7B & .23 & .17 & .18 & .13 & $+.03$ [$.00$, $+.07$]\\
\bottomrule
\end{boundedtabular}
\end{table}
Input-embedding rows of the same words as directions give little or no transfer (${\le}.032$ in 15 of 16
pairs, .09 for SmolLM3-3B$\to$Qwen3-1.7B): the
correspondence must be read from the residual-stream geometry of the lens, not from the embedding table. The
J-direction stacks are strongly correlated (condition number 6--10, effective rank 6--15 of 30, mean $\lvert\cos\rvert$
.37--.63). Interestingly, the cosine-similarity structure of the 30 country directions is about as similar
across models for the logit lens (correlation of Gram matrices .83--.98 for Qwen, OLMo and SmolLM3 pairs) as for
the J-lens (.80--.93), yet J transfers better, so the advantage is not explained by a more similar geometry of the
bases.

\paragraph{Cost of the interface.} The lenses can be cheap on both sides. With J-lenses fit on 30 WikiText prompts
for Qwen3-8B and Qwen3-1.7B (100 for Qwen3-1.7B as a source), cross-model transfer changes by at most .03: Qwen3-8B$\to$Qwen3-1.7B
.38 (public lens: .41), Qwen3-8B$\to$OLMo-3-7B .26 (.26), OLMo-3-7B$\to$Qwen3-1.7B .39 (.39), Qwen3-1.7B$\to$Qwen3-8B
.28 (.28), Qwen3-8B$\to$SmolLM3-3B .39 (.40). 

\begin{table}[t]
\centering\small
\caption{Baselines on held-out countries (map/anchors fit on prompts about 20 training countries; test on 10
others). ridge: linear map between hidden states fit on 380 paired prompts; relrep: relative representations
with 200 paired anchors. ``full'' replaces the whole last-position state; ``$\to$J'' writes only the
J-subspace coordinates predicted by the method.}
\label{tab:baselines}
\begin{boundedtabular}{lccccc}
\toprule
source $\to$ destination & \textbf{J (ours)} & ridge full & ridge $\to$J & relrep full & relrep $\to$J\\
\midrule
Qwen3-8B $\to$ Qwen3-1.7B & .38 & .50 & .16 & .29 & .07\\
Qwen3-8B $\to$ Qwen3-4B & \textbf{.42} & .35 & .07 & .22 & .07\\
Qwen3-8B $\to$ OLMo-3-7B & .26 & .50 & .12 & .23 & .17\\
Qwen3-8B $\to$ Phi-3.5-mini & .30 & .43 & .14 & .22 & .10\\
\bottomrule
\end{boundedtabular}
\end{table}

\paragraph{Baselines.} \Cref{tab:baselines}: without fitting on paired data, J transfer beats zero-shot relative
representations in all pairs, beats a learned ridge stitching map in one pair and reaches 52--76\% of its transfer rate in
the others---while writing only $k{=}30$ numbers instead of a full $d$-dimensional state. Within the same
subspace, J coordinates are about 2--6$\times$ more effective than coordinates predicted by the learned map:
in these comparisons, the vocabulary-indexed coordinates give higher transfer within that subspace.

\begin{figure}[t]
\centering
\paperfigure{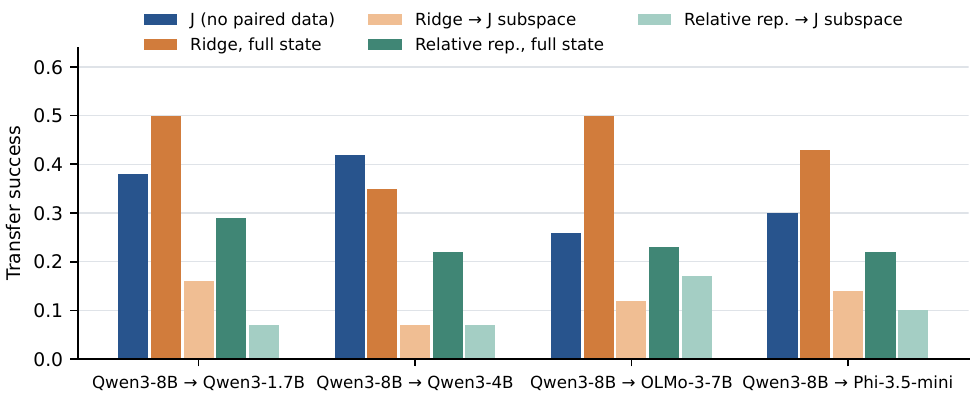}
\caption{Transfer on held-out countries for the four pairs in \autoref{tab:baselines}.
J transfer fits no map to paired prompts and writes $k{=}30$ coordinates. The full-state and J-subspace
variants of the paired-data baselines are shown separately.}
\label{fig:baselines}
\end{figure}

\section{What is transferred?}\label{sec:what}

\paragraph{Redirecting the recipient's answer.} Keeping both dictionaries fixed, we write
$A$'s coordinate for $\pi(j)$ into $B$'s slot $j$. This predicts that $B$ will answer about
$\pi^{-1}(X)$, where $X$ is the source country. A complication is that several countries
share answers. For example, reassigning a country within Europe preserves the continent.
We therefore compare both outcomes on the same subset, requiring three distinct, defined
reference strings for the recipient's original country, $X$ and $\pi^{-1}(X)$.

Across five random derangements and 16 model pairs, the average rate of answering about $X$
fell from 35.2\% before permutation to 1.5\% after it. The reassigned country
received 18.8\%, with a higher rate than $X$ in all 80 comparisons. We give equal weight to
each pair and permutation. Within-continent permutations gave 1.4\% for $X$ and 29.7\% for
the reassigned country on eligible examples. Random orthogonal mixing of the coefficients
gave .01--.05 for $X$ on the full pairs. These controls support a causal role for the
word correspondence. On the unpermuted items, 15 of 16 individual J $-$ logit intervals
exclude zero when clustered by source country. The exception is Phi-3.5$\to$OLMo-3-7B.

\begin{table}[t]
\centering\small
\caption{Same-attribute transfer ($n=208$--255 per pair). Each permutation compares
the true ($X$) and reassigned ($\pi$) targets on identical eligible examples. Random uses five
derangements ($n=139$--203 each), continent one permutation within groups ($n=92$--137).
Rot averages three random rotations. Context uses the first 150 pairs with same-attribute,
other-attribute or explicitly named sources. Cons.\ is agreement conditional on any success
among at least two eligible descriptions. Last column gives individual 95\% intervals clustered
by source country.}
\label{tab:perm}
\begin{boundedtabular}{lccc|cccc|c|cccc|c}
\toprule
 & & & & \multicolumn{2}{c}{perm random} & \multicolumn{2}{c|}{perm continent} & & \multicolumn{4}{c|}{context} & \\
source $\to$ destination & J & logit & rand & $X$ & $\pi$ & $X$ & $\pi$ & rot & same & other & named & cons. & J $-$ logit [clustered CI]\\
\midrule
Qwen3-8B $\to$ Qwen3-1.7B & .41 & .31 & .01 & .02 & .23 & .01 & .35 & .05 & .40 & .36 & .42 & .73 & $+0.099$ [$+0.049$, $+0.150$]\\
Qwen3-32B $\to$ Qwen3-1.7B & .48 & .32 & .00 & .02 & .22 & .03 & .38 & .04 & .44 & .33 & .38 & .70 & $+0.157$ [$+0.105$, $+0.211$]\\
Qwen3-8B $\to$ Qwen3-4B & .48 & .08 & .00 & .01 & .27 & .02 & .41 & .02 & .50 & .44 & .50 & .70 & $+0.393$ [$+0.303$, $+0.487$]\\
Qwen3-1.7B $\to$ Qwen3-8B & .28 & .15 & .00 & .02 & .15 & .01 & .23 & .02 & .32 & .29 & .41 & .65 & $+0.129$ [$+0.087$, $+0.178$]\\
Qwen3-8B $\to$ OLMo-3-7B & .26 & .19 & .00 & .00 & .17 & .00 & .27 & .01 & .24 & .18 & .16 & .73 & $+0.070$ [$+0.027$, $+0.121$]\\
Qwen3-8B $\to$ Phi-3.5 & .28 & .13 & .00 & .01 & .18 & .02 & .28 & .02 & .31 & .29 & .32 & .73 & $+0.155$ [$+0.096$, $+0.216$]\\
OLMo-3-7B $\to$ Qwen3-1.7B & .39 & .30 & .00 & .04 & .19 & .05 & .29 & .05 & .40 & .30 & .29 & .62 & $+0.090$ [$+0.048$, $+0.134$]\\
Phi-3.5 $\to$ Qwen3-1.7B & .40 & .31 & .01 & .02 & .25 & .02 & .38 & .05 & .41 & .33 & .42 & .63 & $+0.090$ [$+0.005$, $+0.167$]\\
Qwen3-8B $\to$ SmolLM3-3B & .40 & .03 & .00 & .01 & .22 & .00 & .35 & .02 & .39 & .35 & .41 & .71 & $+0.370$ [$+0.284$, $+0.463$]\\
OLMo-3-7B $\to$ SmolLM3-3B & .31 & .02 & .00 & .01 & .17 & .03 & .16 & .03 & .33 & .28 & .24 & .58 & $+0.288$ [$+0.226$, $+0.355$]\\
SmolLM3-3B $\to$ Qwen3-1.7B & .41 & .09 & .00 & .02 & .16 & .01 & .31 & .04 & .42 & .32 & .41 & .75 & $+0.318$ [$+0.236$, $+0.413$]\\
SmolLM3-3B $\to$ OLMo-3-7B & .27 & .10 & .00 & .01 & .13 & .01 & .20 & .02 & .34 & .21 & .20 & .67 & $+0.169$ [$+0.110$, $+0.230$]\\
Phi-3.5 $\to$ SmolLM3-3B & .33 & .07 & .00 & .01 & .19 & .01 & .35 & .03 & .38 & .32 & .37 & .70 & $+0.260$ [$+0.181$, $+0.348$]\\
SmolLM3-3B $\to$ Phi-3.5 & .33 & .04 & .00 & .01 & .19 & .01 & .29 & .02 & .34 & .26 & .37 & .75 & $+0.288$ [$+0.193$, $+0.386$]\\
OLMo-3-7B $\to$ Phi-3.5 & .28 & .21 & .00 & .01 & .17 & .00 & .25 & .01 & .29 & .23 & .19 & .54 & $+0.069$ [$+0.025$, $+0.119$]\\
Phi-3.5 $\to$ OLMo-3-7B & .23 & .18 & .00 & .00 & .12 & .01 & .24 & .02 & .20 & .15 & .11 & .47 & $+0.050$ [$-0.010$, $+0.110$]\\
\bottomrule
\end{boundedtabular}
\end{table}

\paragraph{Context invariance.} The same country $X$ can be computed by the source in different contexts
(\autoref{tab:perm}, context columns). Among the first 150 pairs per model pair, we
vary the description of $X$, restricting two-hop sources to prompts the source answered correctly.
Same-attribute transfer ranges from .20 to .50, other-attribute transfer from .15 to .44,
transfer from one-hop prompts naming $X$ from .11 to .50, and transfer from the mean over
eligible two-hop contexts from .19 to .48. Of 2,400 pair instances, 1,759 have three eligible
same-attribute descriptions, 428 have two and 213 have one. Among instances with at least two
eligible descriptions and at least one success, 47--75\% succeed for every eligible description.
This suggests some robustness to context, with substantial remaining variation.

\paragraph{Different questions at source and destination.} If the source asks a \emph{different}
attribute than the destination (e.g.\ $A$: currency of the country where the Colosseum stands; $B$: capital
of the country where the Eiffel Tower stands), success requires $B$ to answer \emph{Rome}, which is
different from the source answer. We obtain the following next-token scores on the synthetic data.
\begin{center}
\small
\begin{boundedtabular}{lrrrr}
\toprule
Source $\to$ destination & $n$ & J & Logit & Random\\
\midrule
Qwen3-8B $\to$ Qwen3-1.7B & 223 & .314 & .233 & .004\\
Qwen3-8B $\to$ OLMo-3-7B & 242 & .207 & .120 & .000\\
Qwen3-8B $\to$ Phi-3.5-mini & 233 & .292 & .206 & .000\\
OLMo-3-7B $\to$ Qwen3-1.7B & 223 & .274 & .148 & .000\\
Qwen3-8B $\to$ SmolLM3-3B & 208 & .351 & .019 & .000\\
SmolLM3-3B $\to$ Qwen3-1.7B & 223 & .332 & .090 & .000\\
\bottomrule
\end{boundedtabular}
\end{center}
These responses are consistent with the recipient using country information to answer its
own question. Copying the source's final answer cannot by itself explain this pattern.
Only aggregate scores were retained for these six comparisons, precluding paired intervals.

\paragraph{A distributed code.} Replacing $c_A$ by a one-hot code for $X$ (at 1--8$\times$ the
destination's typical own-country coordinate) transfers far less at every scale (e.g.\ Qwen3-8B$\to$OLMo-3:
.21 vs at most .07 and Qwen3-32B$\to$Qwen3-1.7B .47 vs at most .29, each on 200 pairs).
This shows that the measured pattern is more effective than this particular one-hot encoding.

\paragraph{Coordinates behave like a graded code.} Writing the interpolation $\kappa(\alpha c_A(X) +
(1-\alpha) c_A(Z))$ of two source states yields a smooth, monotonic trade-off between answering about $X$
and about $Z$ (Qwen3-8B$\to$Qwen3-1.7B, $X$/$Z$ answers: $\alpha{=}0$ .00/.48, $.25$ .04/.31, $.5$ .14/.14,
$.75$ .33/.04, $1$ .42/.01; Qwen3-8B$\to$OLMo-3-7B is analogous, .00/.27 to .27/.00). Averaging the coordinates of
two different source models (Qwen3-8B and OLMo-3-7B) for the same prompt gives .48, between the single sources
(.51 and .44); for Qwen3-8B and Phi-3.5 the average is slightly better than either source (.44 vs .40 and .42): coordinates from different
models are compatible, with no consistent gain from averaging.
With logit-lens coordinates the interpolation has the same shape but a lower ceiling (.34 for $Z$ at $\alpha{=}0$,
.31 for $X$ at $\alpha{=}1$).

\paragraph{Entities without an axis.} Removing 20\% of the countries from both bases (3 random subsets), pairs
whose source country still has an axis transfer at .20--.42 and those without one at .02--.16 in all sixteen pairs
(Qwen3-8B$\to$OLMo-3-7B logit: .12--.13 vs .03--.07): part of the information about an entity is carried by the
coordinates of \emph{other} words. Removing half of the countries ($k{=}15$) reduces transfer to .04--.10 even
for seen countries (Qwen3-8B$\to$OLMo-3-7B): the operator needs a sufficiently rich vocabulary of related words.

\paragraph{Writing at several layers.} Re-reading the source coordinates at three source layers and writing
them into three destination layers raises Qwen3-8B$\to$Qwen3-1.7B transfer from .42 (one layer) to .62 (two)
and .68 (three). The gain is largely generic: logit-lens coordinates written at the same three layers rise
from .31 to .48 and .60, so the J advantage persists (.08--.11) but multi-layer writing is not specific to the
J basis; a random basis stays near zero at every depth. The gain carries over across model families: with
three layers, OLMo-3-7B$\to$Qwen3-1.7B reaches .72 (one layer: .39), Qwen3-8B$\to$Phi-3.5 .54 (.34) and
Qwen3-8B$\to$OLMo-3-7B .36 (.27); Qwen3-1.7B self-transfer goes from .40 to .63. Logit-lens coordinates gain as
well (three layers: OLMo-3-7B$\to$Qwen3-1.7B .53, Qwen3-8B$\to$Phi-3.5 .37, Qwen3-8B$\to$OLMo-3-7B .29), so J keeps
its advantage at every depth (.07--.19); for Qwen3-8B$\to$SmolLM3-3B J rises from .40 to .54 and logit from .03 to .09. A fourth and fifth layer add little (Qwen3-8B$\to$Qwen3-1.7B: .68, .70, .70).

\section{Beyond countries}\label{sec:beyond}

\paragraph{A second domain: people, and which word is the axis.} We built an analogous set with persons as
the latent variable: 30 people whose surnames are single tokens in Qwen3 and OLMo-3 (e.g.\ Einstein, Darwin,
Picasso), three descriptive bridges each (\emph{``the person who formulated the theory of relativity''}) and
three attributes (nationality, field, first name); Phi-3.5's 32k vocabulary has too few single-token surnames.
With surname directions as the basis, transfer fails even within a model: interchange in the span of the 30
surname J-directions reaches only .05 in Qwen3-1.7B, although full-state patching transfers the person (.95),
and cross-model transfer is at chance (Qwen3-8B$\to$OLMo-3-7B .04, logit .02, random .00). The variable exists,
but not along the surname axes. Since the J-lens is defined by what the model will \emph{verbalize}, and a
model asked about \emph{``the person who formulated the theory of relativity''} says \emph{``Albert Einstein''},
we represented each person by the mean of the J-directions of the first name and the surname, i.e.\ of the
tokens it actually produces. Aggregate success then increases (best destination layer, J / logit / random): Qwen3-8B$\to$OLMo-3-7B .28/.13/.00, Qwen3-8B$\to$Qwen3-4B .25/.11/.01, Qwen3-32B$\to$Qwen3-1.7B .28/.23/.00,
Qwen3-8B$\to$Qwen3-1.7B .30/.29/.00, Qwen3-1.7B self .27/.26/.01. As for countries, J leads clearly at middle
layers and converges with the logit lens at the last layers (e.g.\ Qwen3-8B$\to$Qwen3-1.7B at layer 20: .22 vs .06).
Across the seven comparisons in \autoref{tab:people}, random permutations give .01--.03
for the source person and .12--.23 for the reassigned person. Permutations within fields
give .02--.09 and .13--.28, respectively. These descriptive rates use different denominators.
Writing at several layers gives mixed results. For example, in a three-layer intervention
from Qwen3-8B to Qwen3-1.7B, J achieves .26 and logit .38. With different attributes at
source and destination, scores range from .13 to .23 for J, .04 to .19 for logit and
.00 to .01 for random bases (\autoref{app:people}).
The aggregate and permutation results include first-name questions whose answer is already part of a
basis direction. Direct answer transfer can contribute in these cases, leaving the aggregate
ambiguous about the transfer of person identity.
In the seven pairs in \autoref{tab:people}, J transfer ranges from .16 to .90 on first
names, .06 to .29 on nationality, and .00 to .08 on field of work. For example, Qwen3-8B
to OLMo-3-7B gives 26/29, 8/48 and 0/46 respectively. Evidence of person transfer
outside the first-name task is consequently limited.

Full results are in \autoref{tab:people}; with a bootstrap clustered by source person, J $-$ logit excludes zero
in five of seven pairs at the precision shown in the table. Unlike
countries, people without their own axis in the basis are hardly transferred (.02--.10), so the person code is
less distributed over the other words.

\paragraph{Multi-token entities.} Entity directions extend to multi-token names by averaging the lens
directions of the sub-tokens (e.g.\ `` United'', `` States''). On Compositional Celebrities with all 118
birth countries (23 multi-token), pairs whose source country is multi-token sometimes approach the rates for
single-token ones: within Qwen3-1.7B .35/.24/.00 (J/logit/rand; $n{=}29$), within Qwen3-8B .26/.13/.00
($n{=}47$), and across models Qwen3-8B$\to$Qwen3-1.7B .22/.11/.00 ($n{=}27$; single-token sources
.33/.18/.01). Across model families the outcome depends on the \emph{destination}. Writing multi-token entities into Qwen3-1.7B
or SmolLM3-3B works from every source we tried (J vs logit for multi-token sources: Qwen3-8B$\to$SmolLM3-3B .26 vs
.03, OLMo-3-7B$\to$SmolLM3-3B .17 vs .00, OLMo-3-7B$\to$Qwen3-1.7B .22 vs .04, SmolLM3-3B$\to$Qwen3-1.7B .21 vs .05),
whereas writing them into OLMo-3-7B or Phi-3.5 fails from every source (Qwen3-8B$\to$OLMo-3-7B .07 vs .07,
SmolLM3-3B$\to$OLMo-3-7B .00 vs .00, Qwen3-8B$\to$Phi-3.5 .00 vs .03).
For Qwen3-8B as source, using the first sub-token, the mean and the last sub-token gives
.22/.22/.11 into Qwen3-1.7B and .10/.07/.00 into OLMo-3-7B. Into SmolLM3-3B, the first
sub-token gives .31 compared with .26 for the mean. Sample sizes are small (19--48
multi-token source items per pair). The variation across recipients remains unexplained.

\paragraph{Other entity types and attributes.} We also built sets of 29 chemical elements and 30 animals
(\autoref{app:negative}). Transfer there is weak overall, but splitting by attribute is informative: attributes that
require the specific entity (an element's symbol, the name of an animal's young) transfer, with J above logit (e.g.\
name of the young, Qwen3-8B$\to$Qwen3-1.7B .32 vs .20, $\to$SmolLM3-3B .19 vs .08), whereas categorical attributes
that can be answered from a coarse class (state of matter, element family, animal class) do not transfer with any
basis. Arithmetic intermediates and months show no J advantage either. These results are consistent with transfer being easier for some named entities than for the
categorical or numerical intermediates we tested.

\section{Knowledge offloading}\label{sec:offload}

\paragraph{Repairing errors and latent assistance.} On prompts the destination answers incorrectly but
the source answers correctly, writing the source's coordinates for the same prompt repairs 18--34\% of
errors (noise 0--13\%). On the full synthetic set, an always-on experiment with
Qwen3-32B$\to$Qwen3-1.7B raised the score from 62.5\% to 67.0\%. In a separate gating run,
both always-on injection and intervention only when the recipient's top next-token probability
was below .5 achieved 66.7\%, the latter on 16\% of prompts. In a cross-family gating run
(Qwen3-8B$\to$Phi), the baseline was 65.3\%, always-on injection gave 61.6\% and gating on
both low confidence and country disagreement gave 65.0\%. Raising $\kappa$ can hurt assistance.
Always-on
injection at $2\times$ lowers accuracy in every pair (e.g.\ Qwen3-32B$\to$Qwen3-1.7B 62.5$\to$51.0\%), and with a
gate that fires only when the two models' top countries disagree the gain stays at 1--3 points at any scale
(best cross-family: OLMo-3-7B$\to$Qwen3-1.7B 62.5$\to$65.0\% at $1.5\times$, intervening on 18\% of questions;
Qwen3-8B$\to$SmolLM3-3B 58.3$\to$58.8\%). Moving a variable and improving a model with it are different problems:
the latter requires knowing \emph{when} the source is right.

\paragraph{Knowledge offloading.} We use seven Compositional Celebrities categories
(capital, currency, currency abbreviation, top-level domain, calling code and the country's
Spanish and Estonian names). In these 2,611 questions over 95 countries, the smaller model
often misses a birth country that the larger model identifies. Writing the larger model's
J-coordinates on every question, without a textual hint or gating, raises next-token scores
by 3.2--6.2 percentage points across the five pairs in \autoref{tab:offload} at $\kappa$.
At $1.5\kappa$, Qwen3-1.7B reaches .185 against .223 for Qwen3-32B itself.

We count a knowledge gap if the recipient fails both the two-hop question and the
birth-country question but answers the attribute question given the country, and the
source answers the birth-country question correctly. J corrects 16--28\% of these cases at
$\kappa$ and up to 35\% at $1.5\kappa$. Coordinates from a different question with a different
bridge correct 0.5--3.2\%. Random bases yield no overall gain. Logit-lens coordinates
perform similarly to J overall. On SmolLM3-3B, whose logit-lens directions are poor intervention
axes (\autoref{tab:within}), J fixes more knowledge-gap errors (.23 vs .14). The 2,611 questions
comprise seven questions each for 373 people. Resampling people with all their questions,
the 95\% paired bootstrap intervals for the J gain over the unedited recipient are
$[.049,.075]$, $[.020,.044]$, $[.033,.056]$, $[.035,.057]$ and $[.042,.066]$ in the five
pair rows of \autoref{tab:offload} at $\kappa$. All five J $-$ logit intervals include zero.

Scores depend on answer format. For example, calling codes often start with a plus sign,
which alone cannot satisfy the prefix rule. For Qwen3-32B$\to$Qwen3-1.7B, both baseline and
J score zero on calling codes and top-level domains. Country translations can also overlap
with the entity names. In a post-hoc check restricted to capitals, currencies and currency
abbreviations ($n=1,119$), J gains 5.5--10.1 percentage points across the five pairs.
Results vary by attribute. On capitals alone, Qwen3-8B$\to$Qwen3-1.7B loses 1.6 points.

\paragraph{Text hints.} With Qwen3-32B as source, we prepend \emph{``$X$ was born in $C$.''}
using the country with the largest source J-coordinate. For Qwen3-1.7B, Qwen3-4B,
OLMo-3-7B and SmolLM3-3B, the gains are .102, .101, .049 and .128, respectively.
Providing the true country gives .147, .166, .091 and .193. At $\kappa$, J gives
61\%, 44\%, 94\% and 42\% of the gain of the predicted-country hint. With a multiplier
of 1.5 chosen on Qwen3-1.7B and applied to the other recipients, J gains .062--.079.
For OLMo-3-7B the difference between J and the predicted-country hint changes from
$-.003$ [$-.016$, $+.010$] to $+.020$ [$+.007$, $+.034$] (95\% paired intervals
clustered by person). For the other three recipients, text gives larger gains at both scales.
These comparisons measure answer scores only. They do not measure latency or communication cost.

\begin{table}[t]
\centering\small
\caption{Knowledge offloading on Compositional Celebrities: next-token scores of the destination alone, with always-on
injection of the source's coordinates ($\kappa$ label-free; J / logit / random basis), and of the source alone. Gap
fix: fraction of knowledge-gap questions answered correctly after injection (J / logit), and with coordinates from a
different question (wrong source). Text-hint baselines are given in the text.}
\label{tab:offload}
\begin{boundedtabular}{lcccccc|ccc}
\toprule
 & & \multicolumn{3}{c}{with injection} & & & \multicolumn{3}{c}{gap fix}\\
source $\to$ destination & dst alone & J & logit & rand & src alone & $n_{\text{gap}}$ & J & logit & wrong src\\
\midrule
Qwen3-32B $\to$ Qwen3-1.7B & .106 & .168 & .169 & .101 & .223 & 199 & .26 & .27 & .01\\
\quad same, $1.5\times\kappa$ & .106 & .185 & .192 & .101 & .223 & 199 & .32 & .33 & .01\\
Qwen3-8B $\to$ Qwen3-1.7B & .106 & .138 & .143 & .099 & .168 & 146 & .21 & .23 & .01\\
Qwen3-32B $\to$ Qwen3-4B & .143 & .188 & .194 & .140 & .223 & 141 & .28 & .25 & .03\\
\quad same, $1.5\times\kappa$ & .143 & .205 & .221 & .139 & .223 & 141 & .35 & .32 & .02\\
Qwen3-32B $\to$ OLMo-3-7B & .165 & .211 & .216 & .159 & .223 & 187 & .16 & .14 & .03\\
\quad same, $1.5\times\kappa$ & .165 & .235 & .245 & .154 & .223 & 187 & .30 & .29 & .02\\
Qwen3-32B $\to$ SmolLM3-3B & .149 & .203 & .202 & .144 & .223 & 103 & .23 & .14 & .02\\
\quad same, $1.5\times\kappa$ & .149 & .222 & .224 & .142 & .223 & 103 & .34 & .28 & .02\\
\bottomrule
\end{boundedtabular}
\end{table}

\section{J-space as a distillation target}
The original motivation for this work was to use J-space for knowledge distillation: aligning a student's
intermediate J-readouts with the teacher's (lens-KL, including the DistillLens setting~\citep{dhakal2026distilllens})
or training the student to use J-directions as its causal channel (interchange-intervention distillation,
\citealp{wu2022causal}). In four settings none of these beats standard knowledge distillation, although J-lens
targets consistently beat logit-lens targets; J-guided interchange distillation does transfer the causal channel to
unseen entities without improving accuracy. Details, and an implementation pitfall that had produced spurious gains
(stale bf16 weight casts under a long-lived \texttt{torch.autocast} context), are in \autoref{app:distill}.

\section{Related work}
\textbf{Workspace and lenses.} \citet{gurnee2026workspace} introduced the J-lens and J-space on Claude.
J++ improves readout~\citep{ayonrinde2026jpp}, and \citet{ostrow2026theory} analyze the lens's preference for
coherent, amplified directions. Concept Lens uses token-level clues to construct and intervene on multi-token
concept representations~\citep{gong2026concept}. We study cross-model transfer and compare lenses as
intervention bases.

\textbf{Latent multi-hop reasoning.} \citet{yang2024latent,yang2024shortcuts,press2023compositionality}
study whether models compose facts latently. We use Compositional Celebrities and TwoHopFact to study the
bridge representation. Interchange interventions build on causal abstraction
work~\citep{geiger2024das,wu2022causal}. Related distillation objectives use intermediate representations
or lens readouts~\citep{dhakal2026distilllens,fang2026latentmopd,yang2026lastopd,oprd2026}.

\textbf{Cross-model alignment.} Model stitching fits maps between representations
~\citep{lenc2015equivariance,bansal2021revisiting}. Learned maps can transfer features or steering
interventions~\citep{chen2025stitching,lrth2025,ventriloquist2026,agarwal2026cross,cardenas2026transfer}.
Relative representations use shared anchors~\citep{moschella2023relative}, shared sparse dictionaries
learn a common feature space~\citep{ognev2026sharedsae}, and activation interfaces and verbalizers use
learned adapters or alignment~\citep{uai2026,uav2026}. Within-model activation patching can also
transfer concepts across languages~\citep{dumas2025tongue}.
\citet{murphy2026platonic} fit a rotation between J-spaces using shared words and use it to transfer
steering directions across modalities. Here, independently fitted lenses supply a word-indexed
coordinate system for each language model. The transfer operator uses the word correspondence
directly and moves prompt-specific activations without fitting a cross-model map.
\paragraph{Jacobian-based communication.} \citet{wang2026jcomm} transmit 32 selected
normalized inner products alongside a continuous input channel. The recipient reconstructs
an update using its regularized dual dictionary and adds it at message positions.
They also test cross-family communication with different tokenizers. Our intervention
instead extracts least-squares coefficients using the source dictionary and replaces
the recipient's coefficients at the last prompt position. A fixed dictionary allows us
to predict which alternative entity should govern a response when we permute the entries.
We do not compare the systems' end-to-end task performance.

\section{Limitations}
(i) Transfer is partial: 23--48\% of destination answers switch to the source's entity with a label-free scale
(17--68\% with scale calibration alone in \autoref{tab:kappa}). The knowledge-offloading gains vary by destination and scale. (ii) The positive results concern named entities the model would verbalize: mostly single-token countries, and
some transfer in the people domain, where first-name answers can overlap with the basis; multi-token entities transfer into Qwen3 and SmolLM3 but not into OLMo-3 or
Phi-3.5; arithmetic intermediates, months and categorical attributes of elements and animals do not show the effect
(\autoref{app:negative}). (iii) The main transfer tasks use two-hop factual questions and edit the last prompt position;
we have not tested destination questions that require further reasoning steps after the transferred entity, nor
longer reasoning chains. (iv) Layers are chosen by sweeps (\autoref{fig:layers} shows that results hold over a
range of layers); one pair (Phi-3.5$\to$OLMo-3-7B) is not significant under a bootstrap clustered by entity. (v) Lenses
were fit on WikiText; the effect of fine-tuning on lens/model alignment was not studied, and a tuned lens for
Qwen3-32B did not fit on one GPU.
(vi) Prefix matching is sensitive to tokenization and can credit ambiguous completions.
The six-token check covers only four synthetic comparisons. The evidence establishes what
the intervention can change, but does not identify a unique mechanism for unedited reasoning.

\section{Conclusion}
A fixed dictionary of J-lens directions lets one model change which country another
model answers about, even when the questions ask for different attributes. Permuting the
dictionary correspondence often redirects the response to a predictable alternative.
Transfer is partial and depends on the entity domain. J-directions outperform logit-lens
directions on most held-out synthetic comparisons. Both improve next-token scores on
Compositional Celebrities by similar amounts, and conventional distillation remains
competitive with all J-based objectives we tested. A next step is to test whether the
recipient can use the transferred entity over several subsequent reasoning steps.

\bibliographystyle{plainnat}
\bibliography{refs}

\appendix
\section{Implementation details}\label{app:impl}
\paragraph{Lenses.} We use the \href{https://huggingface.co/neuronpedia/jacobian-lens}{public Neuronpedia J-lenses}
for Qwen3 and OLMo-3. Neuronpedia's fitting recipe uses up to 1,000 WikiText-103 prompts per model and stops
early when the maps stabilize. Phi-3.5-mini lenses and the
30/100-prompt ablation lenses were fit with the \href{https://github.com/anthropics/jacobian-lens}{Anthropic reference implementation}.
Tuned lenses were trained on WikiText-103 with documents packed into fixed-length sequences.

\paragraph{Directions and subspaces.} For token $c$ at layer $\ell$,
$u_{\ell,c}=\J_\ell^\top(g\odot w_c)$. The main experiment averages over distinct
single-token forms of each word, varying case and leading whitespace. If none exists, it
uses the first non-blank sub-token of the space-prefixed name. For Phi-3.5 this occurs
for Thailand, Kenya, Nigeria and Morocco. Excluding pairs with any of these four names as
source or destination leaves 156--182 pairs per comparison. J remains above logit for all
six Phi comparisons (.22--.43 vs .14--.32) with the original dictionaries. The separate
multi-token study averages sub-token directions for space-prefixed names unless otherwise
specified. Within-model interchange uses an orthonormal basis $Q$ from QR decomposition
(computed in fp32),
cross-model writing uses the pseudo-inverse $U^{+}$ of the non-orthogonalized stack. Random controls are
Gaussian matrices of the same shape with a fixed seed.

\paragraph{Interventions.} Layer indices are zero-based and refer to the output
of a decoder block. Unless specified, the update acts at the last prompt position
of a single layer. Celebrity prompts include two fixed question--answer demonstrations
about Leonardo da Vinci and Mozart. The source and destination layers of
each main cross-model pair are listed in \autoref{tab:layers}. \autoref{fig:layers} shows sweeps for five
configurations.

\begin{table}[ht]
\centering\small
\caption{Source and destination layers used for the sixteen cross-model pairs (number of layers in parentheses).}
\label{tab:layers}
\begin{boundedtabular}{lcc|lcc}
\toprule
pair & src & dst & pair & src & dst\\
\midrule
Qwen3-8B (36) $\to$ Qwen3-1.7B (28) & 30 & 22 & Qwen3-8B $\to$ SmolLM3-3B (36) & 30 & 26\\
Qwen3-32B (64) $\to$ Qwen3-1.7B & 56 & 22 & SmolLM3-3B $\to$ Qwen3-1.7B & 28 & 22\\
Qwen3-8B $\to$ Qwen3-4B (36) & 30 & 26 & OLMo-3-7B $\to$ SmolLM3-3B & 26 & 26\\
Qwen3-1.7B $\to$ Qwen3-8B & 22 & 30 & SmolLM3-3B $\to$ OLMo-3-7B & 28 & 28\\
Qwen3-8B $\to$ OLMo-3-7B (32) & 30 & 28 & Phi-3.5 $\to$ SmolLM3-3B & 24 & 28\\
Qwen3-8B $\to$ Phi-3.5 (32) & 30 & 22 & SmolLM3-3B $\to$ Phi-3.5 & 28 & 22\\
OLMo-3-7B $\to$ Qwen3-1.7B & 26 & 22 & OLMo-3-7B $\to$ Phi-3.5 & 26 & 24\\
Phi-3.5 $\to$ Qwen3-1.7B & 24 & 22 & Phi-3.5 $\to$ OLMo-3-7B & 24 & 30\\
\bottomrule
\end{boundedtabular}
\end{table}

\paragraph{Scale.} The main synthetic comparison uses separate medians of absolute
coefficients over the first 40 sampled pairs for each basis. No example-wise matching
enters the ratio. Cross-attribute probes use the first 40 correct destination items and
the first 40 sampled sources. The held-out protocol estimates scale on development items
only. Celebrity offloading uses the first 60 questions in category-sorted order, after
shuffling within each category. The offloading source layers are 60 (Qwen3-32B) and 30
(Qwen3-8B). Recipient layers are 22, 26, 28 and 26 respectively for Qwen3-1.7B,
Qwen3-4B, OLMo-3-7B and SmolLM3-3B.

\begin{table}[ht]
\centering\small
\caption{Control subspaces (within-model, synthetic set, layers as in \autoref{tab:within}, with separate control runs and up to 246 cross-attribute pairs). J: country
words; Jcap: answer words (capitals); Jother: 30 unrelated words; rand: Gaussian. Cross: cross-attribute
interchange success. Ablate: accuracy after projecting the subspace out (lower = more necessary). Ablating
answer directions is expected to hurt because it removes the answer signal itself; the informative control
for Jcap is the cross-attribute test.}
\label{tab:controls}
\begin{boundedtabular}{llcccc|cccc}
\toprule
 & & \multicolumn{4}{c|}{cross} & \multicolumn{4}{c}{ablate}\\
model & layer & J & Jcap & Jother & rand & J & Jcap & Jother & rand\\
\midrule
Qwen3-1.7B & 22 & .34 & .12 & .00 & .00 & .71 & .76 & .94 & .96\\
Qwen3-4B & 30 & .30 & .13 & .01 & .00 & .74 & .73 & .97 & 1.00\\
Qwen3-8B & 30 & .29 & .15 & .00 & .00 & .80 & .75 & .99 & 1.00\\
Qwen3-14B & 34 & .17 & .09 & .00 & .00 & .78 & .72 & 1.00 & 1.00\\
Qwen3-32B & 56/58 & .16 & .08 & .00 & .00 & .75 & .72 & 1.00 & .99\\
OLMo-3-7B & 26 & .17 & .06 & .00 & .00 & .71 & .72 & .99 & .99\\
Phi-3.5-mini & 24 & .30 & .10 & .00 & .00 & .58 & .70 & .98 & 1.00\\
SmolLM3-3B & 28 & .29 & .14 & .00 & .00 & .72 & .76 & .99 & .99\\
\bottomrule
\end{boundedtabular}
\end{table}

\paragraph{Statistics.} We bootstrap paired differences on the same examples.
Unless specified, the unit is the prompt pair. For \autoref{tab:perm} we sample source countries
with replacement, include every prompt pair from each sampled country with its multiplicity,
and take the 2.5th and 97.5th percentiles over 50,000 draws. For offloading we resample
people (10,000 draws). These intervals describe individual comparisons with fixed model
and layer choices. They do not correct for multiple comparisons or layer selection.

\paragraph{Distillation.} Student weights are kept in fp32 with bf16 autocast;
the autocast weight cache is cleared (\texttt{torch.clear\_autocast\_cache()}) after every optimizer step (see \autoref{app:distill}).
Learning rates were swept and $3\cdot10^{-6}$ was best for the two-hop setting. In the dolly setting the
teacher is LoRA-SFT'd on dolly-15k and the LM head is applied only at response positions.

\section{Distillation with J-space targets}\label{app:distill}\label{sec:distill}
We distill Qwen3-8B into Qwen3-1.7B (shared tokenizer).

\paragraph{Lens-KL.} Loss $=\mathrm{KD} + \beta\,\frac{1}{|P|}\sum_{(\ell_T,\ell_S)\in P}D(\mathrm{lens}_T(h^T_{\ell_T})\,\|\,\mathrm{lens}_S(h^S_{\ell_S}))$
with layers matched by relative depth. Four settings: (a) two-hop task with country split (240 train / 117
held-out prompts); (b) LM distillation on WikiText-103 with zero-shot evaluation; (c) variants with frozen
student head, sparse top-$k$ alignment, warm-up decay, and a 4B teacher; (d) the DistillLens setting:
dolly-15k with a dolly-SFT'd teacher (Rouge-L 36.2), 500 held-out instructions, JSD on intermediate readouts.

\begin{table}[t]
\centering\small
\caption{Distillation results (3 seeds unless noted). Two-hop: accuracy on held-out countries; dolly:
Rouge-L on 500 held-out instructions (mean of 3 seeds).}
\label{tab:distill}
\begin{boundedtabular}{lcc}
\toprule
method & two-hop held-out acc. & dolly Rouge-L\\
\midrule
SFT student & -- & 32.94\\
KD & \textbf{.744} $\pm$ .012 & \textbf{33.13}\\
KD + J-lens KL/JSD & .712 $\pm$ .015 & \textbf{33.13}\\
KD + logit-lens KL/JSD (DistillLens) & .698 $\pm$ .004 & 32.78\\
KD + tuned-lens KL & .726 $\pm$ .007 & --\\
KD + J-guided interchange distillation & .721 $\pm$ .018 & --\\
KD + logit-guided interchange distillation & .718 $\pm$ .012 & --\\
\bottomrule
\end{boundedtabular}
\end{table}

\paragraph{Results.} \Cref{tab:distill}: no intermediate objective improves over KD. J-lens targets beat
logit-lens targets in every setting (dolly: on each of three seeds, $+0.35$ Rouge-L on average), so if one
uses intermediate readout alignment, the J-lens is the better choice---but the alignment itself adds nothing
on top of KD. On WikiText distillation (4 data-order seeds), warm-up J-KL matches KD (two-hop zero-shot .614
vs .615); constant-weight J-KL hurts (.605 vs .625) less than logit-KL (.577). J-guided interchange
distillation does transfer the causal channel to unseen entities (interchange success on held-out countries
.68 vs .40 for KD) without improving accuracy.

\paragraph{A pitfall.} Our first round of interchange-distillation experiments showed large gains
($+8$ points over KD). They were caused by running the whole training loop inside a single
\texttt{torch.autocast} context: autocast caches bf16 casts of weights and does not invalidate them after
in-place optimizer updates, so forward passes kept using the initial linear weights and only embeddings and
norms were effectively trained. Clearing the cache after each step (\texttt{torch.clear\_autocast\_cache()})
removed the gains. A 20-line reproduction without any lens (one fp32 linear layer trained with Adam to output
zero, whole loop inside one autocast block) shows the effect directly: the loss seen inside the loop stays
at its initial value for all 200 steps while the fp32 weights drift ($\lVert W-W_0\rVert=128$) and the true loss
grows from 0.33 to 303; with the cache cleared, the loss goes to zero (PyTorch 2.15).

\section{People domain}\label{app:people}
\begin{table}[!htbp]
\centering\small
\caption{People as the latent variable (full-name basis: mean of first-name and surname J-directions; columns as in
\autoref{tab:perm}; field of work replaces continent for the semantic permutation). The aggregate includes first-name questions
whose answers contribute to the basis. Here $X$ uses all pairs and $\pi$ only distinct targets. Last column: J $-$ logit with a
bootstrap CI clustered by source person.}
\label{tab:people}
\begin{boundedtabular}{lrccc|cccc|c|cccc|c}
\toprule
 & & & & & \multicolumn{2}{c}{perm random} & \multicolumn{2}{c|}{perm field} & & \multicolumn{4}{c|}{context} & \\
source $\to$ destination & $n$ & J & logit & rand & $X$ & $\pi$ & $X$ & $\pi$ & rot & same & other & named & cons. & J $-$ logit [clustered CI]\\
\midrule
Qwen3-8B $\to$ Qwen3-1.7B & 133 & .27 & .23 & .00 & .03 & .23 & .09 & .28 & .01 & .32 & .14 & .18 & .69 & $+.05$ [$+.00$, $+.10$]\\
Qwen3-32B $\to$ Qwen3-1.7B & 133 & .28 & .23 & .01 & .01 & .19 & .07 & .23 & .02 & .30 & .11 & .18 & .64 & $+.05$ [$+.01$, $+.10$]\\
Qwen3-8B $\to$ Qwen3-4B & 142 & .25 & .11 & .01 & .02 & .12 & .06 & .25 & .01 & .24 & .18 & .21 & .63 & $+.15$ [$+.09$, $+.22$]\\
Qwen3-8B $\to$ OLMo-3-7B & 123 & .28 & .13 & .00 & .02 & .20 & .06 & .24 & .01 & .27 & .14 & .17 & .75 & $+.15$ [$+.08$, $+.22$]\\
Qwen3-8B $\to$ SmolLM3-3B & 129 & .29 & .05 & .01 & .02 & .19 & .09 & .19 & .00 & .31 & .15 & .16 & .72 & $+.24$ [$+.16$, $+.33$]\\
OLMo-3-7B $\to$ Qwen3-1.7B & 133 & .17 & .15 & .00 & .02 & .13 & .02 & .15 & .01 & .16 & .17 & .27 & .56 & $+.02$ [$-.06$, $+.09$]\\
SmolLM3-3B $\to$ Qwen3-1.7B & 133 & .28 & .20 & .00 & .03 & .22 & .05 & .13 & .02 & .33 & .20 & .21 & .71 & $+.08$ [$+.01$, $+.15$]\\
\bottomrule
\end{boundedtabular}
\end{table}
Cross-attribute transfer for people (J / logit / random): Qwen3-8B $\to$ Qwen3-1.7B .13/.08/.01,
Qwen3-8B $\to$ OLMo-3-7B .13/.04/.00, OLMo-3-7B $\to$ Qwen3-1.7B .23/.19/.00,
Qwen3-8B $\to$ SmolLM3-3B .14/.05/.01, and SmolLM3-3B $\to$ Qwen3-1.7B .15/.09/.00.
Calibrating $\kappa$ helps little for people (best multiplier: Qwen3-8B $\to$ Qwen3-1.7B J .32, logit .31;
Qwen3-8B $\to$ OLMo-3-7B .28 vs .24).

\section{Negative and weak results: arithmetic, months, chemical elements, animals}\label{app:negative}
\paragraph{Arithmetic.} Prompts of the form \emph{``Let $x = a + b$. Then $x - c =$ ''} with single digits make the
intermediate value $x$ a latent variable (accuracy .32 for Qwen3-1.7B and .30 for Qwen3-8B). Interchange in the span
of the ten digit directions succeeds only at the last layers, where full-state patching does too and the answer
digit itself is being written (Qwen3-1.7B layer 26: full .93, J .91, logit .91, tuned .84; Qwen3-8B layer 34: .95, .94,
.94, .69). The cross test, which requires moving $x$ rather than the answer, stays near zero for every basis (best
layer: Qwen3-1.7B J .08, logit .10, tuned .04; Qwen3-8B J .02, logit .02), so no lens exposes $x$ as a writable
variable in these models.

\paragraph{Chemical elements.} We built a set of 29 elements whose names are single tokens in Qwen3, OLMo-3 and
SmolLM3 (three bridges each, e.g.\ \emph{``the element with atomic number 26''}, \emph{``the element that rusts when
exposed to water''}; attributes: chemical symbol, state at room temperature, family). Accuracy is .33--.64. Full-state
patching transfers the element (.91--.99 at late layers), but no word basis does: within-model interchange in the span of
element-name directions stays at or below .09 (Qwen3-1.7B, Qwen3-8B, OLMo-3-7B), cross-model transfer at .05--.17 with J
barely above logit, and excluding the symbol attribute (whose answer is itself a basis word), name, symbol and
name+symbol bases all give .00--.10, at the level of random bases. Unlike countries and people, the latent variable
used for state and family questions does not lie along the directions of words the model would say.

\paragraph{Animals, and which attributes need the entity.} An analogous set of 30 animals (e.g.\ \emph{``the animal
that spins webs''}; attributes: class, number of legs, name of the young) behaves the same way overall (within-model
J $\le$ .06, full patching .74--.95). Splitting both domains by attribute separates two cases. For attributes that are
idiosyncratic to the entity, J-interchange does work, though more weakly than for countries: element symbol
(Qwen3-1.7B .18 vs logit .05; Qwen3-8B .15 vs .14) and name of the young (Qwen3-1.7B .12 vs .04; Qwen3-8B .14 vs .08).
For categorical attributes that can be answered from a coarse class (state of matter, family, animal class) transfer
is usually low (.00--.10, logit alike, with one exception at .29 vs .08 for SmolLM3-3B
state). The model may answer from a coarse class, or the entity may be encoded outside
the tested directions. Restricting cross-model transfer to the idiosyncratic attribute
confirms this for animals (name of the young; J / logit: Qwen3-8B$\to$Qwen3-1.7B .32/.20, $\to$OLMo-3-7B .21/.18,
$\to$SmolLM3-3B .19/.08; 25--40 pairs each), reaching the level of countries, whereas element symbols remain weak
(.00--.18).

\paragraph{Months.} With months as the bridge (\emph{``the month right after the month in which Halloween falls''};
attributes next/previous month and season), J and logit-lens subspaces perform alike (same-attribute interchange:
Qwen3-1.7B .65 vs .65, $n{=}26$; Qwen3-8B .28 vs .23, $n{=}40$; cross test .05--.19 for both). Because the answers
are themselves months, the bridge and the answer share the same vocabulary axes, which confounds the test.


\end{document}